\pdfoutput=1
\documentclass[10pt,twocolumn,letterpaper]{article}

\usepackage[letterpaper,top=0.9in,bottom=0.95in,left=0.75in,right=0.75in,columnsep=0.3in]{geometry}
\usepackage{amsmath,amssymb}
\usepackage{newtxtext,newtxmath}
\usepackage[T1]{fontenc}
\usepackage{microtype}
\usepackage{graphicx}
\usepackage{booktabs}
\usepackage{multirow}
\usepackage[table]{xcolor}
\usepackage{tikz}
\usetikzlibrary{positioning,arrows.meta,calc,fit,backgrounds,shapes.misc}
\usepackage[font=small,labelfont=bf,labelsep=period,skip=4pt]{caption}
\usepackage{enumitem}
\usepackage[numbers,sort&compress]{natbib}
\usepackage[colorlinks=true,linkcolor=linkblue,citecolor=linkblue,urlcolor=linkblue]{hyperref}
\usepackage[capitalise,nameinlink]{cleveref}
\crefname{section}{Sec.}{Secs.}
\crefname{table}{Tab.}{Tabs.}
\crefname{figure}{Fig.}{Figs.}
\crefname{appendix}{App.}{Apps.}

\definecolor{linkblue}{HTML}{1B64BE}
\definecolor{ours}{HTML}{257DE0}
\definecolor{oursl}{HTML}{84B9F3}
\definecolor{ada}{HTML}{F47230}
\definecolor{tdeed}{HTML}{00B894}
\definecolor{ink}{HTML}{191919}
\definecolor{ink2}{HTML}{5C5C5C}
\definecolor{rule}{HTML}{E9E9E9}
\definecolor{tint}{HTML}{EEF5FD}

\newcommand{\pos}[1]{\textcolor{ours}{#1}}
\newcommand{\negv}[1]{\textcolor{ada}{#1}}
\newcommand{\ci}[2]{\scriptsize$[#1,\,#2]$}

\newcommand{\figref}[1]{Fig.~\ref{#1}}
\setlist{leftmargin=*,itemsep=1pt,topsep=2pt}

\title{\vspace{-0.6em}\Large\bfseries TSpot: A Simple Ensemble Sets the One-Frame State of the Art\\ in Tennis Event Spotting\\[2pt]
\large Verified on Shared Frames with Paired, Pre-Registered Statistics}
\author{\begin{tabular}{c@{\hspace{3em}}c}
Kaijun Lin$^{\ast}$ & Qijie Feng$^{\ast}$\\
{\small Babson College} & {\small Shanghai United International School}\\
{\small\texttt{klin5@babson.edu}} & {\small\texttt{jfeng8035@gmail.com}}\\[3pt]
\multicolumn{2}{c}{\footnotesize $^{\ast}$Equal contribution; joint first authors.}
\end{tabular}}
\date{}

\begin{document}
\twocolumn[{%
\maketitle
\vspace{-1.2em}
\begin{center}
\includegraphics[width=\textwidth]{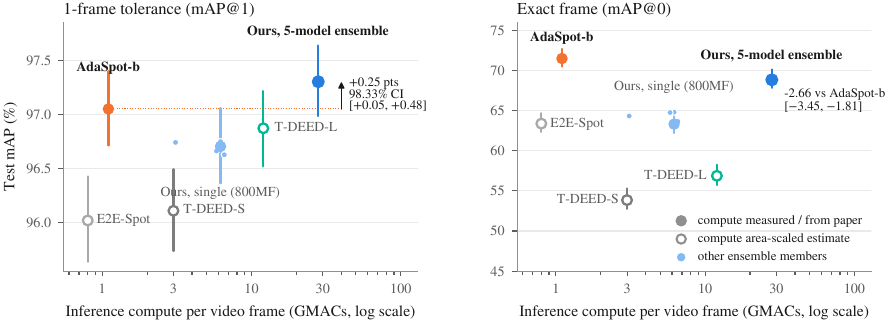}
\vspace{-1.0em}
\captionof{figure}{\textbf{Accuracy versus inference compute on the re-acquired E2E-Spot tennis test set} (9 matches, 1622 clips, 660k frames). Every point is a model re-run on the same frames and scored with the same function; bars are 95\% clip-bootstrap intervals. \emph{Left:} at 1-frame tolerance, the 5-model ensemble is the only system significantly above AdaSpot-b (paired difference $+0.25$, Bonferroni 98.33\% CI). Each single model (light blue) is below it. \emph{Right:} at exact-frame tolerance, AdaSpot-b is significantly better, using at most $1/25$ of the compute. Hollow markers: compute estimated by scaling the input area of published numbers (\cref{sec:compute}).}
\label{fig:teaser}
\end{center}
\vspace{0.6em}
}]

\begin{abstract}
We present TSpot, a precise event spotter for broadcast tennis that reaches 97.30 test mAP@1 on the E2E-Spot tennis benchmark, the highest 1-frame accuracy of any model we could run. TSpot averages the per-frame probabilities of five RegNet-Y spotters with gate-shift temporal mixing and a BiGRU head, then applies soft-NMS; it needs no extra data, crops or pose input. Published results on this benchmark come from different copies of the videos and carry no uncertainty: they reach 97.45, but on our frames the same released checkpoints score 96.87--97.05. We therefore verify the claim directly. We re-run the official weights of E2E-Spot, T-DEED (small and large) and AdaSpot-b on the same frames, score every model with one evaluation function, and compare clip by clip with a paired bootstrap whose every test-set inspection was registered in advance and corrected for. TSpot is significantly above every re-run model at 1-frame tolerance, including AdaSpot-b ($+0.25$ mAP@1, Bonferroni-corrected 98.33\% CI $[+0.05,+0.48]$), and it is also significantly above AdaSpot-b at 2 and 4 frames. The lead belongs to the ensemble: each of its five members, used alone, is significantly below AdaSpot-b at 1 frame. AdaSpot-b remains significantly better at the exact frame (by at least 2.66 mAP@0) and uses at least $25\times$ less compute. A per-class analysis locates that gap in far-court swings, where AdaSpot's high-resolution crops matter. We also report every validation-gated attempt to close the single-model and exact-frame gaps, including out-of-fold self-distillation, which matches the ensemble's exact-frame accuracy with one model; none passed its pre-registered gate. Prediction files, bootstrap code and the registration log are available from the authors on request.
\end{abstract}

\section{Introduction}
\label{sec:intro}

Precise event spotting (PES) asks a model to name \emph{when} an event happens to within one or two frames, not just whether a segment contains it~\cite{hong2022spotting}. On broadcast tennis, events are ball bounces, swings and serves for each of the two players. Following the E2E-Spot benchmark of \citet{hong2022spotting}, a prediction counts if it lands within $\delta$ frames of an annotation, and accuracy is reported as mAP@$\delta$. The benchmark has become crowded. E2E-Spot reported 96.1 mAP@1 in 2022, and T-DEED~\cite{xarles2024tdeed,xarles2025tdeedrevisited} and AdaSpot~\cite{xarles2026adaspot} have since moved the number to about 97.4. The gaps between successive methods are now a few tenths of a point. All of these numbers were measured on the authors' own copies of the videos. On our copy the same released checkpoints score 96.87--97.05 (\cref{tab:repro}), and TSpot's 97.30 should be read against those re-runs, not against the published values.

Gaps of that size are hard to interpret for three reasons that the field rarely controls.
\emph{(i) The videos are not fixed.} The benchmark distributes annotations and YouTube identifiers, not pixels, so each group evaluates on its own download. With the same post-processing, the same official E2E-Spot checkpoint scores 97.0 on the AdaSpot authors' copy~\cite{xarles2026adaspot} and 96.0 on ours (\cref{tab:repro}). That difference is larger than most published improvements.
\emph{(ii) Uncertainty is not reported.} The test set has 19k events in 1.6k clips. A paired, clip-level bootstrap~\cite{efron1993bootstrap,koehn2004significance} puts the 95\% interval of a 0.25-point mAP@1 difference at about $\pm0.18$ (\cref{sec:results}).
\emph{(iii) The test set is reused.} Each configuration and post-processing rule that is scored on the test set spends some of its validity~\cite{dwork2015reusable,recht2019imagenet}.

We introduce TSpot, a deliberately plain spotter, and show that a five-model TSpot ensemble sets a new state of the art at 1-frame tolerance. To make that claim mean something at the scale of a few tenths of a point, we verify it under a protocol that removes all three confounds above, and we report exactly where the new system does \emph{not} lead. Our contributions are:
\begin{itemize}
\item \textbf{TSpot, a new 1-frame state of the art.} Five RegNet-Y spotters with gate-shift temporal mixing~\cite{sudhakaran2020gsm} and a BiGRU, averaged per frame, reach 97.30 mAP@1, significantly above all four re-run models at 1-frame tolerance, and significantly above AdaSpot-b at 2 and 4 frames as well (\cref{sec:method,sec:results}).
\item \textbf{Same-frames verification.} We re-run the released checkpoints of E2E-Spot, T-DEED (S/L) and AdaSpot-b on one re-acquired copy of the test set, using the authors' own inference code, and score all of them with one function and each model's own best post-processing rule (\cref{sec:protocol}).
\item \textbf{Paired, pre-registered statistics.} Every comparison is a clip-level paired bootstrap ($B{=}10^4$). Every test-set inspection was registered in advance, and intervals are Bonferroni-corrected~\cite{dunn1961multiple} for the number of inspections~\cite{nosek2018preregistration} (\cref{sec:stats}).
\item \textbf{Where the gain comes from, and its limits.} The lead comes from ensembling, not from a better single model: each member alone is significantly below AdaSpot. AdaSpot keeps a significant exact-frame advantage that is concentrated in far-court swings, the class where its high-resolution crops apply (\cref{sec:analysis}). We also report every validation-gated attempt to close the gap, including the failures (\cref{sec:negative}).
\end{itemize}

\section{Related work}
\label{sec:related}

\paragraph{Event spotting in sports.} Action spotting localises events at a single timestamp. SoccerNet~\cite{giancola2018soccernet,deliege2021soccernetv2} popularised it with tolerances of seconds. Temporal action localisation~\cite{zhang2022actionformer} instead predicts intervals. \citet{hong2022spotting} introduced \emph{precise} spotting with frame-level tolerances and an end-to-end model, E2E-Spot. It combines a RegNet-Y~\cite{radosavovic2020regnet} trunk, gate-shift temporal mixing~\cite{lin2019tsm,sudhakaran2020gsm} and a bidirectional GRU~\cite{cho2014gru}, and is trained on dense per-frame labels. T-DEED~\cite{xarles2024tdeed} adds an encoder--decoder that sharpens temporal discriminability and uses soft-NMS~\cite{bodla2017softnms} at inference. \citet{santra2025precise} add long-range refinement modules to the backbone and report 96.21 mAP@1 on tennis; no code or weights are public, so we cannot re-run it. UGLF~\cite{tran2024uglf} adds a vision-language branch and reports no tennis results. AdaSpot~\cite{xarles2026adaspot} adds adaptive high-resolution crops to a low-resolution stream and reports the best published exact-frame tennis numbers. Our model is deliberately close to E2E-Spot. The point of this paper is the evaluation, and an architecture close to the baseline makes the role of ensembling easy to isolate.

\paragraph{Reliable benchmarking.} Small leaderboard gaps are often within seed and data noise~\cite{bouthillier2021variance}. Paired resampling tests are standard in NLP~\cite{koehn2004significance,dror2018hitchhiker} but uncommon in video understanding. Re-collecting a test set can shift accuracy by more than the gap between methods~\cite{recht2019imagenet}, and repeated use of a holdout erodes its validity~\cite{dwork2015reusable}. Pre-registration~\cite{nosek2018preregistration} fixes the analysis before the data are seen. We apply all three practices to PES.

\paragraph{Ensembles and distillation.} Averaging independently trained networks is a strong, well-understood baseline~\cite{dietterich2000ensemble,lakshminarayanan2017deepensembles}. Distillation~\cite{hinton2015distilling} and weight averaging~\cite{wortsman2022soups} try to recover the ensemble's gain within a single model. We test the first and find the second inapplicable (\cref{sec:negative}).

\section{Benchmark and protocol}
\label{sec:protocol}

\subsection{Data}
The tennis benchmark of \citet{hong2022spotting} annotates 28 broadcast matches with six classes: \{near, far\}-court $\times$ \{serve, swing, bounce\}. \Cref{tab:data} lists the splits. The validation clips come from the same 19 matches as the training clips. Validation scores are therefore optimistic, by about 1.8 points mAP@1 in our runs, and we use them only to rank alternatives, never as estimates of test accuracy. We re-acquired all 28 matches from YouTube and decoded frames at the annotated frame rate. For each video we estimated a constant offset to the annotation timeline with a registered alignment procedure, and we verified that the frame counts match the annotations. For AdaSpot, which needs high-resolution input, we additionally decoded the nine test matches at $796{\times}448$ from the same stream, with identical frame counts.

\begin{table}[t]
\centering\small
\caption{\textbf{E2E-Spot tennis splits} after re-acquisition. Validation clips come from the training matches; test matches are held out.}
\label{tab:data}
\begin{tabular}{lrrrr}
\toprule
Split & Matches & Clips & Frames & Events \\
\midrule
Train & 19 & 1{,}368 & 483{,}071 & 10{,}976 \\
Val   & (19) & 455 & 161{,}568 & 3{,}642 \\
Test  & 9 & 1{,}622 & 660{,}679 & 19{,}173 \\
\bottomrule
\end{tabular}
\vspace{-0.4em}
\end{table}

\subsection{Metric and post-processing}
For each class we rank predictions by score and match them greedily to unmatched annotations within $\delta$ frames, using the reference implementation of \citet{hong2022spotting}. AP is the interpolated area under the precision--recall curve, and mAP@$\delta$ averages AP over the six classes, for $\delta \in \{0,1,2,4\}$. Raw per-frame scores are post-processed by one of six rules: none; hard NMS with window 1 or 2; or soft-NMS~\cite{bodla2017softnms} with window $w \in \{1,2,3\}$ and quadratic decay $d^2/(w{+}1)^2$, as in the public T-DEED code. \textbf{Our} rule is chosen on validation (soft-NMS, $w{=}2$). \textbf{Each baseline} receives the rule that is best on the \emph{test} set by mAP@1, which is soft-NMS $w{=}2$ for all four. This choice favours the baselines, so our comparisons are conservative.

\subsection{Re-running the published models}
For each baseline we ran the authors' released code, at a pinned commit, with the released tennis checkpoint, verified by SHA-256. For AdaSpot we use the larger of its two variants, AdaSpot$_b$ with a RegNet-Y 400MF trunk~\cite{xarles2026adaspot}, written AdaSpot-b below. We used the authors' window, overlap and test-time augmentation settings. AdaSpot was run in fp32 on its $796{\times}448$ clips. \Cref{tab:repro} compares the published numbers with our re-runs. Under the published post-processing, every model loses 0.3 to 1.5 points mAP@1 on our copy. The loss is largest on the four US Open matches, where the re-acquired encodes differ most. We attribute it to the different copy and not to our inference. We used the authors' own inference and scoring code, and for T-DEED and AdaSpot the gap shrinks to at most 0.13 points at 2-frame tolerance, as expected if the copies differ by small temporal or encoding perturbations. Published results also average over seeds, while one checkpoint is released. \textbf{All comparisons below are therefore between re-runs on identical frames; we never compare our numbers with published ones.}

\begin{table}[t]
\centering\small
\caption{\textbf{Published versus re-run} test mAP (\%) of the released checkpoints. Re-runs use the authors' code on our re-acquired copy, scored with each model's best rule unless stated. $\Delta$: re-run minus published. Published T-DEED numbers are from its extended version~\cite{xarles2025tdeedrevisited}; published AdaSpot numbers are a mean over several training seeds, while one checkpoint is released. $^\ast$Same E2E-Spot checkpoint re-run with soft-NMS on the AdaSpot authors' copy~\cite{xarles2026adaspot}. $^\S$Rules of the original paper: @1 without NMS, @2 with NMS ($\pm1$ frame).}
\label{tab:repro}
\setlength{\tabcolsep}{3pt}
\begin{tabular}{lccccc}
\toprule
 & \multicolumn{2}{c}{Published} & \multicolumn{2}{c}{Re-run (ours)} & \\
\cmidrule(lr){2-3}\cmidrule(lr){4-5}
Model (rule) & @1 & @2 & @1 & @2 & $\Delta$@1 \\
\midrule
E2E-Spot~\cite{hong2022spotting} (paper)$^\S$ & 96.1 & 97.7 & 94.65 & 97.25 & $-1.45$ \\
E2E-Spot (soft)$^\ast$ & 97.01 & 97.68 & 96.02 & 97.51 & $-0.99$ \\
T-DEED-S~\cite{xarles2025tdeedrevisited} & 97.03 & 97.92 & 96.11 & 97.79 & $-0.92$ \\
T-DEED-L~\cite{xarles2025tdeedrevisited} & 97.45 & 97.97 & 96.87 & 97.89 & $-0.58$ \\
AdaSpot-b~\cite{xarles2026adaspot} & 97.36 & 97.79 & 97.05 & 97.82 & $-0.31$ \\
\bottomrule
\end{tabular}
\vspace{-0.6em}
\end{table}

\subsection{Statistics and pre-registration}
\label{sec:stats}
Clips are the resampling unit. For a pair of systems we draw $B{=}10{,}000$ bootstrap samples of the 1622 test clips with a fixed seed. Each replicate recomputes both systems' mAP on the \emph{same} clips, which gives a percentile interval for their difference. We call a difference \emph{significant} only if the corrected interval excludes zero. Before each test-set inspection, we wrote down the exact system, rule, comparisons and decision criterion. There were four inspections in total (\cref{tab:ledger}). Intervals are reported at the Bonferroni level for the inspections made up to the time of the claim: 98.33\% after three and 98.75\% after four. All exploration after the third inspection, including every experiment in \cref{sec:negative}, was gated on validation results against thresholds fixed in advance.

\begin{table}[t]
\centering\small
\caption{\textbf{Test-set ledger.} Each row is one registered inspection; rows 1--2 are superseded. For row 3, the variant (stride, flip) and rule were chosen on validation. No other configuration was scored on the test set.}
\label{tab:ledger}
\begin{tabular}{cll}
\toprule
\# & Scored system & Role \\
\midrule
1 & 2 models, stride 50 & first registered system \\
2 & 5 models, stride 50 & registered upgrade \\
3 & 5 models, stride 25 & \textbf{reported system} \\
4 & each of the 5 members & single-model report \\
\bottomrule
\end{tabular}
\vspace{-0.6em}
\end{table}

\section{TSpot: a simple ensemble spotter}
\label{sec:method}

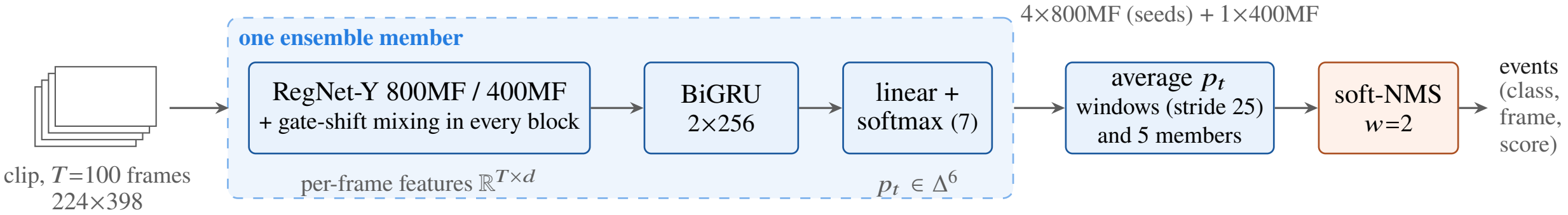
\begin{figure*}[t]
\centering
\begin{tikzpicture}[
  font=\footnotesize,
  box/.style={draw=#1!70!black, fill=#1!10, rounded corners=2pt, line width=0.5pt, minimum height=0.95cm, align=center, inner sep=3pt},
  box/.default=ours,
  arr/.style={-{Stealth[length=4pt,width=3.5pt]}, line width=0.6pt, draw=ink2},
  lab/.style={font=\scriptsize, text=ink2, align=center}
]
\foreach \i in {0,1,2,3} {
  \draw[fill=white, draw=ink2, line width=0.4pt] ($(0,0)+(0.07*\i,0.07*\i)$) rectangle +(1.05,0.62);
}
\node[lab, anchor=north] at (0.65,-0.08) {clip, $T{=}100$ frames\\$224{\times}398$};
\node[box, minimum width=3.0cm] (trunk) at (4.0,0.4) {RegNet-Y 800MF / 400MF\\[-1pt]{\scriptsize + gate-shift mixing in every block}};
\node[lab, below=1pt of trunk] {per-frame features $\mathbb{R}^{T\times d}$};
\node[box, minimum width=1.6cm, right=0.55cm of trunk] (gru) {BiGRU\\[-1pt]{\scriptsize $2{\times}256$}};
\node[box, minimum width=1.55cm, right=0.45cm of gru] (cls) {linear +\\[-1pt]softmax {\scriptsize (7)}};
\node[lab, below=1pt of cls] {$p_t \in \Delta^{6}$};
\draw[arr] (1.4,0.4) -- ($(trunk.west)+(-0.2,0)$);
\draw[arr] (trunk) -- (gru);
\draw[arr] (gru) -- (cls);
\begin{scope}[on background layer]
\node[draw=ours!60, dashed, rounded corners=3pt, line width=0.5pt, fit=(trunk)(gru)(cls), inner xsep=6pt, inner ysep=13pt, fill=tint] (member) {};
\end{scope}
\node[font=\scriptsize\bfseries, text=ours, anchor=north west] at (member.north west) {one ensemble member};
\node[box, minimum width=2.05cm, right=0.75cm of cls] (avg) {average $p_t$\\[-1pt]{\scriptsize windows (stride 25)}\\[-1pt]{\scriptsize and 5 members}};
\node[box=ada, minimum width=1.45cm, right=0.45cm of avg] (nms) {soft-NMS\\[-1pt]{\scriptsize $w{=}2$}};
\node[lab, right=0.3cm of nms, text width=1.25cm, align=left] (out) {\textcolor{ink}{events}\\[-1pt](class, frame, score)};
\draw[arr] (member.east |- cls) -- (avg);
\draw[arr] (avg) -- (nms);
\draw[arr] (nms) -- (out);
\node[lab, above=7pt of avg] {$4{\times}$800MF (seeds) $+\,1{\times}$400MF};
\end{tikzpicture}
\vspace{-0.4em}
\caption{\textbf{Model.} Each member follows E2E-Spot~\cite{hong2022spotting}. A RegNet-Y trunk~\cite{radosavovic2020regnet} has a gate-shift module~\cite{sudhakaran2020gsm} that mixes a gated quarter of the channels across neighbouring frames, followed by a bidirectional GRU and a 7-way (6 events + background) per-frame classifier. At test time, overlapping 100-frame windows (stride 25) and five members are averaged frame by frame before soft-NMS. A single member at stride 50 costs 3.1\,GMACs per video frame; the ensemble at stride 25 costs 28.0.}
\label{fig:model}
\vspace{-0.6em}
\end{figure*}

\paragraph{Architecture.} \Cref{fig:model} shows one member. Frames of size $224{\times}398$ pass through an ImageNet-initialised RegNet-Y 800MF (or 400MF) trunk~\cite{radosavovic2020regnet}. Every residual block is preceded by a gate-shift module~\cite{sudhakaran2020gsm}: a learned $\tanh$ gate routes a quarter of the channels one frame forward or backward, with zero padding at clip boundaries and the gates initialised to zero. A bidirectional GRU (256 units per direction) and a linear layer produce a 7-way softmax per frame. The 800MF member has 7.3\,M parameters and costs 1.56\,GMACs per frame per forward pass; the 400MF member has 5.0\,M and costs 0.77.

\paragraph{Training.} Each member is trained for 50 epochs of 5000 random 100-frame windows, with batch size 8 and AdamW~\cite{loshchilov2019adamw} (learning rate $3{\times}10^{-4}$, weight decay 0.01, 3 warm-up epochs, then cosine decay). Training runs in bf16. Foreground classes get weight 5 in the cross-entropy. Augmentation uses random 224-pixel horizontal crops, per-window colour jitter and mixup~\cite{zhang2018mixup} between windows. We keep an EMA of the weights (decay 0.999) and select the EMA checkpoint on validation every 5 epochs. Members differ only in random seed (800MF: seeds 2022, 1, 2, 3) or trunk (400MF).

\paragraph{Inference.} Each member scores full-width, overlapping 100-frame windows, and overlapping probabilities are averaged per frame. We then average the five members' per-frame probabilities and apply soft-NMS with $w{=}2$. Stride (25 versus 50), horizontal-flip test-time augmentation and the post-processing rule were all chosen on validation, and only the selected variant was scored on the test set (inspection \#3).

\section{Results}
\label{sec:results}

\begin{table*}[t]
\centering\small
\caption{\textbf{Main results on the re-acquired test set} (mAP, \%). All rows are scored on identical frames with one function; baselines use their best test-set rule. \emph{Right block:} paired clip-bootstrap difference (ensemble $-$ baseline) with 95\% and Bonferroni 98.33\% intervals. Colour marks differences whose corrected interval excludes zero (\pos{ours higher}, \negv{baseline higher}). $^\dagger$@0 comparisons with models trained on another copy of the videos are confounded by residual cross-copy frame alignment and are not interpreted, except where the baseline is \emph{better} despite this. $^\ddagger$Compute estimated by scaling the input area of published numbers.}
\label{tab:main}
\setlength{\tabcolsep}{3.6pt}
\begin{tabular}{l rr cccc @{\hspace{10pt}} cccc}
\toprule
 & Params & GMACs & \multicolumn{4}{c}{Test mAP} & \multicolumn{4}{c}{Ours (ens.) $-$ baseline: $\Delta$, 98.33\% CI below} \\
\cmidrule(lr){4-7}\cmidrule(lr){8-11}
Model & (M) & /frame & @0 & @1 & @2 & @4 & @0 & @1 & @2 & @4 \\
\midrule
E2E-Spot 200MF~\cite{hong2022spotting} & 4.5 & $\sim$0.8$^\ddagger$ & 63.41 & 96.02 & 97.51 & 97.81 & {+5.46}$^\dagger$ & \pos{+1.29} & \pos{+0.53} & \pos{+0.35}\\[-2pt]
 & & & & & & & & \ci{+1.05}{+1.53} & \ci{+0.37}{+0.67} & \ci{+0.21}{+0.50} \\
T-DEED-S~\cite{xarles2024tdeed} & 16.4 & $\sim$3$^\ddagger$ & 53.86 & 96.11 & 97.79 & 98.15 & {+15.01}$^\dagger$ & \pos{+1.20} & \pos{+0.25} & +0.01\\[-2pt]
 & & & & & & & & \ci{+0.93}{+1.46} & \ci{+0.08}{+0.41} & \ci{-0.14}{+0.17} \\
T-DEED-L~\cite{xarles2024tdeed} & 64.3 & $\sim$12$^\ddagger$ & 56.89 & 96.87 & 97.89 & \textbf{98.16} & {+11.98}$^\dagger$ & \pos{+0.43} & +0.14 & +0.01\\[-2pt]
 & & & & & & & & \ci{+0.23}{+0.65} & \ci{+0.00}{+0.31} & \ci{-0.14}{+0.18} \\
AdaSpot-b~\cite{xarles2026adaspot} & 10.6 & 1.1 & \textbf{71.53} & 97.05 & 97.82 & 97.99 & \negv{$-$2.66} & \pos{+0.25} & \pos{+0.21} & \pos{+0.17}\\[-2pt]
 & & & & & & & \ci{-3.45}{-1.81} & \ci{+0.05}{+0.48} & \ci{+0.07}{+0.37} & \ci{+0.03}{+0.32} \\
\midrule
Ours, single 800MF (s1) & 7.3 & 6.2 & 63.34 & 96.70 & 97.79 & 98.02 & \multicolumn{4}{c}{\footnotesize see \cref{tab:single}} \\
\rowcolor{tint}
\textbf{Ours, 5-model ensemble} & 34.1 & 28.0 & 68.87 & \textbf{97.30} & \textbf{98.03} & \textbf{98.16} & \multicolumn{4}{c}{\footnotesize ---} \\
\bottomrule
\end{tabular}
\vspace{-0.6em}
\end{table*}

\begin{figure*}[t]
\centering
\includegraphics[width=\textwidth]{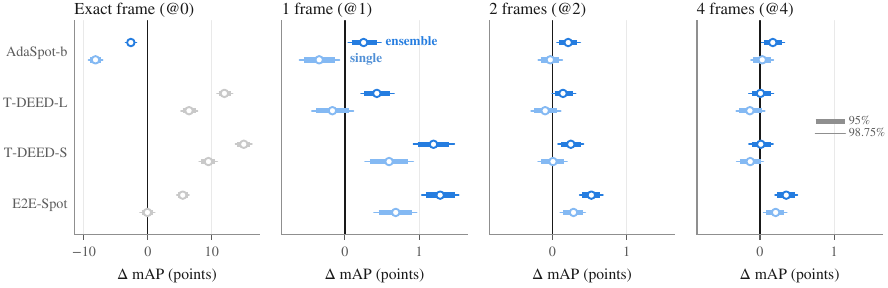}
\vspace{-1.5em}
\caption{\textbf{Paired test-set differences} (points of mAP, ours $-$ baseline) for the 5-model ensemble (dark) and its headline single member (light), at four tolerances. Thick bars: 95\% clip-bootstrap interval; thin bars: Bonferroni 98.75\% (four inspections). A comparison is significant if the thin bar clears zero. Grey @0 comparisons are not interpreted, because baselines trained on a different video copy are penalised by residual frame misalignment.}
\label{fig:forest}
\vspace{-0.6em}
\end{figure*}

\paragraph{Ensemble versus the state of the art.} \Cref{tab:main} and \figref{fig:teaser} give the main result. The ensemble reaches 97.30 test mAP@1, the highest of the compared models on identical frames. Its paired advantage over every baseline is significant at the corrected 98.33\% level: $+0.25$ over AdaSpot-b, $+0.43$ over T-DEED-L, $+1.20$ over T-DEED-S and $+1.29$ over E2E-Spot. It also holds at the 98.75\% level after the fourth inspection; the interval against AdaSpot-b is $[+0.05,+0.49]$. Against AdaSpot-b the ensemble is also ahead at 2 and 4 frames. Against T-DEED-L it ties at 4 frames, and at 2 frames the interval touches zero ($[+0.00,+0.31]$). \figref{fig:forest} shows all paired intervals.

\paragraph{What the result does not say.} Four limits apply. \emph{First,} AdaSpot-b is significantly better at exact-frame accuracy ($-2.66$ mAP@0, $[-3.45,-1.81]$). AdaSpot was trained on another copy of the videos, and cross-copy misalignment is expected to hurt rather than help it, so we read this as a genuine advantage. The $-2.66$ is also a lower bound: rules are chosen by mAP@1, and under its best exact-frame rule (no NMS) AdaSpot-b reaches 75.14 mAP@0 (\cref{sec:negative}). \emph{Second,} when both systems use the original hard NMS ($w{=}1$) instead of soft-NMS, the ensemble's 1-frame lead over AdaSpot ($+0.27$, 96.59 vs.\ 96.33) is significant at 95\% but not after correction ($[-0.01,+0.55]$). \emph{Third,} the ensemble costs 28.0 GMACs per video frame against AdaSpot's 1.1, at least $25\times$ more (\cref{sec:compute}). \emph{Fourth,} and most important for interpreting the field, the lead belongs to the ensemble, not to the architecture.

\paragraph{Single models.} \Cref{tab:single} lists all five members, as registered before inspection \#4. None of them is competitive with AdaSpot-b at 1 frame. All five are significantly \emph{below} it (98.75\% intervals entirely negative). All five tie with T-DEED-L, and all are significantly above T-DEED-S and E2E-Spot. Ensembling adds $+0.55$ to $+0.67$ mAP@1 and $+4$ to $+5.5$ mAP@0 over the members. A plain E2E-Spot-style network, well trained, therefore matches T-DEED-L. Beating AdaSpot-b at 1 frame took five of them.

\begin{table}[t]
\centering\small
\caption{\textbf{Every ensemble member, scored alone} (test, stride 25, soft-NMS $w{=}2$; inspection \#4). $\Delta$@1 vs.\ AdaSpot-b (97.05) with Bonferroni 98.75\% interval. All five are significantly lower.}
\label{tab:single}
\setlength{\tabcolsep}{3pt}
\begin{tabular}{lcccc}
\toprule
Member & @0 & @1 & @2 & $\Delta$@1 vs.\ AdaSpot-b \\
\midrule
800MF s1 (headline) & 63.34 & 96.70 & 97.79 & \negv{$-$0.35} \ci{-0.61}{-0.07} \\
800MF s2022 & 64.83 & 96.75 & 97.80 & \negv{$-$0.30} \ci{-0.56}{-0.04} \\
400MF & 64.36 & 96.74 & 97.84 & \negv{$-$0.31} \ci{-0.56}{-0.04} \\
800MF s2 & 63.67 & 96.63 & 97.74 & \negv{$-$0.42} \ci{-0.70}{-0.16} \\
800MF s3 & 64.79 & 96.66 & 97.82 & \negv{$-$0.39} \ci{-0.65}{-0.12} \\
\midrule
\rowcolor{tint} 5-model ensemble & 68.87 & 97.30 & 98.03 & \pos{+0.25} \ci{+0.05}{+0.49} \\
\bottomrule
\end{tabular}
\vspace{-0.6em}
\end{table}

\section{Analysis}
\label{sec:analysis}

All analyses in this section are descriptive. They use only prediction files that were already scored in the registered inspections, select nothing, and reproduce the registered aggregate numbers exactly (checked by the analysis script).

\begin{figure}[t]
\centering
\includegraphics[width=\columnwidth]{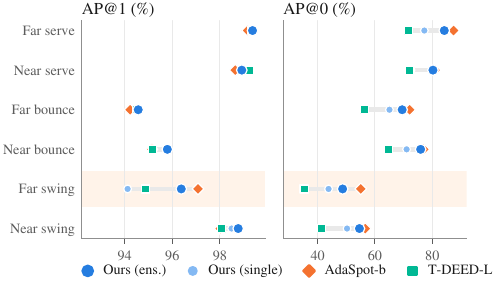}
\vspace{-1.6em}
\caption{\textbf{Per-class test AP} at 1 frame (left) and exact frame (right). The highlighted row, far-court swing, is the only class where AdaSpot-b leads at 1 frame, and it is where AdaSpot-b's exact-frame lead is largest.}
\label{fig:perclass}
\vspace{-0.6em}
\end{figure}

\paragraph{Where does the 1-frame lead come from?} \figref{fig:perclass} breaks mAP down by class. At 1 frame, the ensemble gains most over AdaSpot-b on bounces (far $+0.34$, near $+0.65$) and near-court swings ($+0.75$). It \emph{loses} on far-court swings (96.38 vs.\ 97.08), the class where the hitter is smallest in the frame. At exact-frame tolerance, AdaSpot-b is ahead on every class, and its largest margin is again on far-court swings (55.0 vs.\ 48.7 AP@0). This is the pattern one would expect from AdaSpot's adaptive high-resolution crops: they help most where the relevant pixels are fewest. In our validation analysis, far-court swings also account for 19 of the 34 confident false positives (score $\geq 0.8$) that lie 2--3 frames from an annotation. Correcting just those 19 peaks by one frame would raise the validation mAP@1 of our headline member from 98.71 to 99.11, above the ensemble.

\begin{figure*}[t]
\centering
\includegraphics[width=\textwidth]{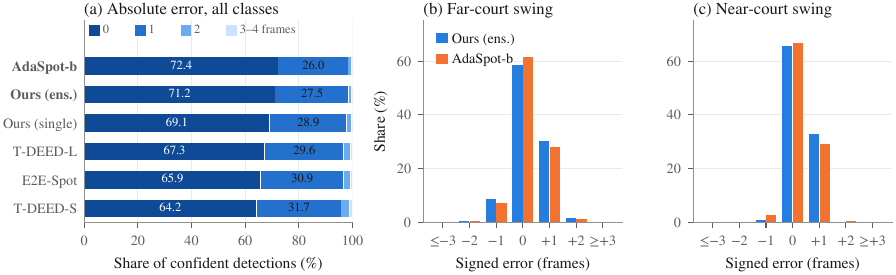}
\vspace{-1.4em}
\caption{\textbf{Localisation error of confident detections} (score $\geq$ 0.5, matched within 4 frames; test). (a) Nearly all residual error is one frame; systems differ in how much mass sits exactly on the annotation. (b, c) Signed error for swings. All systems are late (+1) far more often than early, a shared bias consistent with the annotation convention.}
\label{fig:offsets}
\vspace{-0.6em}
\end{figure*}

\paragraph{Localisation errors.} For each system we matched confident detections (score $\geq 0.5$) to annotations with the metric's greedy rule at $\delta{=}4$ and recorded the signed error (\figref{fig:offsets}). Two observations stand out. First, almost all residual error is exactly one frame. Across systems, about 96--99\% of confident matches are within $\pm1$, so mAP@1 is nearly saturated, and what separates models is the split between 0 and $\pm1$. AdaSpot-b has the most exact detections (72.4\%), followed by our ensemble (71.2\%). Ensembling moves 2.1 points of mass from $\pm1$ to 0 relative to its member. Second, every system, including the four trained on the authors' copy of the videos, errs \emph{late} about three times as often as early (e.g.\ 22.3\% vs.\ 6.5\% for the ensemble). The bias is shared by models trained on two different copies, so it is more likely an annotation convention (e.g.\ labelling the last frame before contact) than a misalignment of our copy. It limits mAP@0 for all methods. A constant shift of predictions cannot remove it, because most detections are already exact.

\begin{figure}[t]
\centering
\includegraphics[width=\columnwidth]{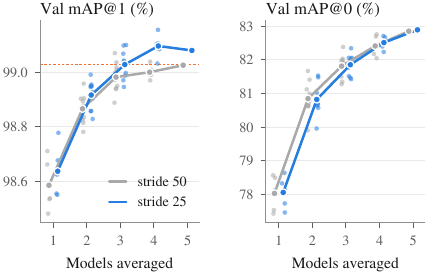}
\vspace{-1.6em}
\caption{\textbf{Ensemble size and stride} (validation only; soft-NMS $w{=}2$). Dots: every subset of the five members; lines: mean over subsets. Dashed orange: the pre-registered single-model gate of \cref{sec:negative} (the 5-model, stride-50 validation score, 99.03).}
\label{fig:ens}
\vspace{-0.8em}
\end{figure}

\paragraph{How much ensemble is needed?} \figref{fig:ens} evaluates every subset of the five members on validation ($2^5{-}1{=}31$ subsets at each of two strides). Gains are steep and then saturate. Going from one to two members adds $+0.28$ mAP@1 on average (stride 25), and from four to five adds nothing ($99.10 \to 99.08$). Exact-frame accuracy keeps improving, from $78.1$ to $82.9$ mAP@0. A stride of 25 helps by $+0.05$ to $+0.10$ mAP@1 once three or more members are averaged. A single member never reaches the 99.03 bar that we later set for single models, and every 4-member subset at stride 25 exceeds it. Ensembling is the dominant effect.

\begin{figure*}[t]
\centering
\includegraphics[width=\textwidth]{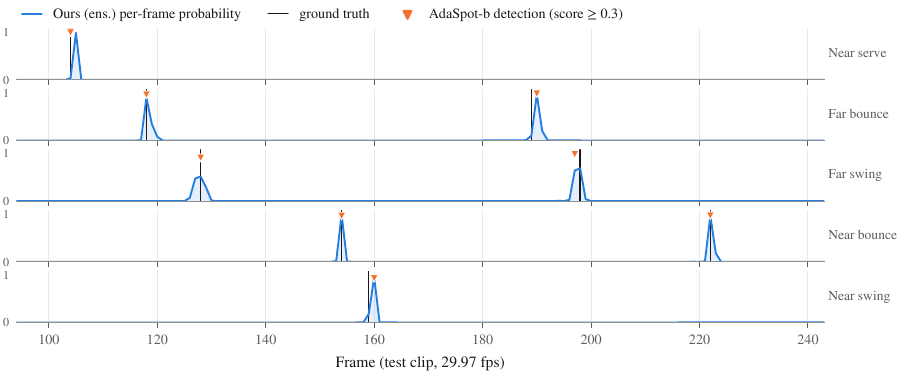}
\vspace{-1.3em}
\caption{\textbf{Per-frame probabilities on a test rally} (US Open 2015 men's final; chosen at random with a fixed seed among clips with a far-court swing). Blue: ensemble probability per class; black: annotations; orange: AdaSpot-b detections. Far-court swings produce the broadest, least confident peaks.}
\label{fig:trace}
\vspace{-0.6em}
\end{figure*}

\paragraph{Qualitative example.} \figref{fig:trace} shows the ensemble's per-frame probabilities on a test rally chosen at random with a fixed seed. Peaks are one to three frames wide and sit on or one frame after the annotation. The two far-court swings have the broadest, lowest peaks, consistent with \figref{fig:perclass}.

\section{What did not close the remaining gaps}
\label{sec:negative}

\begin{figure}[t]
\centering
\includegraphics[width=\columnwidth]{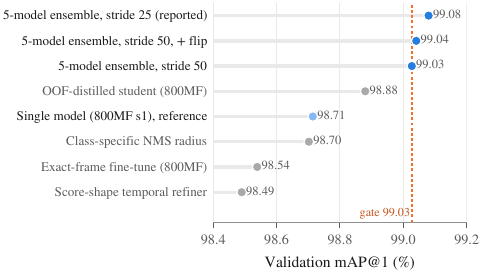}
\vspace{-1.4em}
\caption{\textbf{Validation gate.} Validation mAP@1 of every post-hoc attempt (grey) against the pre-registered gate (dashed). Blue: ensemble variants for reference. No single-model attempt reached the gate, so none was scored on the test set.}
\label{fig:gate}
\vspace{-0.8em}
\end{figure}

\paragraph{The single-model gap at 1 frame.} After the ensemble result, we tried to get a \emph{single} model past AdaSpot-b. Because the test set had already been inspected three times, each attempt had to pass a validation gate fixed in advance: validation mAP@1 at least 99.03 (the 5-model score at stride 50), and a paired bootstrap share at least 0.80 above the headline member. Only a model that passed both would be scored on the test set. None passed (\figref{fig:gate}), and the test set was not touched again.

\begin{itemize}
\item \textbf{Out-of-fold self-distillation~\cite{hinton2015distilling}.} The ensemble's soft labels on the training set are nearly one-hot. The mean probability on annotated frames is 0.984, so in-sample distillation would transfer little. We therefore trained four 400MF teachers, each on a different set of training matches with the remaining matches held out. Their out-of-fold probabilities supervised an 800MF student (soft-label weight 0.5, 50 epochs). The student improves on its parent: validation mAP@1 is 98.88 vs.\ 98.71 (paired share 0.85, which passes that criterion), and mAP@0 is 82.7 vs.\ 79.0. It still misses the 99.03 gate. Its exact-frame gain is examined below.
\item \textbf{Exact-frame fine-tuning.} Starting from the 800MF member, we fine-tuned for 10 epochs at a low learning rate with an added local temporal softmax loss and up-weighted hard negatives, against a control fine-tuned identically without them. Both fell \emph{below} their parent (validation mAP@1 98.54 and 98.56 vs.\ 98.71; mAP@0 76.6 and 76.8 vs.\ 79.0), so the fine-tuning schedule itself hurt and the experiment does not isolate the added losses. It failed its gate.
\item \textbf{Class-specific NMS radii:} 98.70 vs.\ 98.71. Both validation halves got slightly worse, so we rejected it.
\item \textbf{A learned temporal refiner on score shapes,} cross-fitted over four match folds: 98.49. The refiner learned to leave peaks unchanged and chose the correct direction for only 17--27\% of displaced peaks.
\item \textbf{Weight averaging (model soups~\cite{wortsman2022soups}).} The members were trained from different seeds without a shared fine-tuning start. Their head weights are almost uncorrelated, so a soup is not applicable.
\item \textbf{Flip test-time augmentation} for the ensemble: $+0.01$ at stride 50 and $-0.04$ at stride 25 (99.05 vs.\ 99.08). Not adopted.
\end{itemize}

\paragraph{The exact-frame gap.} At 0 frames the comparison is harder than \cref{tab:main} suggests: AdaSpot-b's own rule table on the test set, computed when the baselines were re-run, gives 75.14 mAP@0 without NMS, against 71.53 under soft-NMS. A credible exact-frame claim therefore needs a large gain, and we registered a gate before scoring anything new. Two candidates were allowed: the distilled student alone, and the ensemble with the student as a sixth member, both at stride 25 and each with the post-processing rule that maximises validation mAP@0. The reference is the 5-model ensemble under its best mAP@0 rule (no NMS, 85.52). A candidate needed validation mAP@0 at least 3.0 points above the reference, a paired share above zero of at least 0.95, and validation mAP@1 (soft-NMS) of at least 99.03. \Cref{tab:at0} shows the outcome. The student alone matches the 5-model ensemble at the exact frame ($+0.03$), which is notable for a single model but not a gain. Adding it to the ensemble gives a reliable $+0.98$ (95\% CI $[+0.69,+1.28]$, share 1.00) and keeps mAP@1 at 99.13, but stays 2.0 points short of the gate. The test set was not inspected. Closing the exact-frame gap probably needs what AdaSpot has and we lack: higher-resolution input for the far-court player.

\begin{table}[t]
\centering\small
\setlength{\tabcolsep}{3pt}
\caption{\textbf{Exact-frame gate} (validation, stride 25, rule chosen by validation mAP@0). $\Delta$ is the paired difference to the 5-model ensemble. The gate required mAP@0 $\geq$ 88.52, share $\geq$ 0.95 and mAP@1 $\geq$ 99.03.}
\label{tab:at0}
\begin{tabular}{l c c c c c}
\toprule
Candidate & mAP@0 & $\Delta$@0 & Share & mAP@1 & Pass \\
\midrule
5-model ens.\ (ref.) & 85.52 & --- & --- & 99.08 & --- \\
Student alone & 85.54 & $+0.03$ & 0.52 & 98.91 & no \\
5 members + student & 86.50 & $+0.98$ & 1.00 & 99.13 & no \\
\bottomrule
\end{tabular}
\vspace{-0.6em}
\end{table}

\section{Limitations}
\label{sec:limits}

\begin{itemize}
\item \textbf{One benchmark, broadcast only.} All results are on professional broadcast tennis. In a separate zero-shot check on 13 amateur phone videos, the spotter produced essentially no detections, so the model is not usable outside broadcast footage.
\item \textbf{Home advantage.} Our models were trained on our copy of the videos, while the baselines were trained on the authors' copy. This favours us at every tolerance and is why we do not interpret @0 gains over T-DEED and E2E-Spot. It does not explain AdaSpot's @0 lead, which survives the handicap.
\item \textbf{Compute.} The reported system is a 5-model ensemble at stride 25. Every baseline is a single model, and AdaSpot-b uses at most 1/25 of the compute. We make no efficiency claim.
\item \textbf{Test-set reuse.} The test set was inspected four times, under registered plans, and intervals are corrected accordingly. Baselines' post-processing rules were chosen on the test set, which favours them.
\item \textbf{Optimistic validation.} The validation clips share matches with the training clips. Validation scores are about 1.8 points above test scores and serve only to rank alternatives.
\item \textbf{Baseline variance.} We re-ran one released checkpoint per baseline. Published AdaSpot numbers are means over several training seeds, which we cannot reproduce without the other checkpoints.
\end{itemize}

\section{Conclusion}
\label{sec:conclusion}

TSpot, a five-model ensemble of a plain 2022-style spotter, is the most accurate system on the E2E-Spot tennis benchmark at 1-frame tolerance, and the margin holds on shared frames under paired, corrected statistics. The claim is specific. No single member beats the strongest published model, AdaSpot-b, which keeps a real exact-frame advantage, concentrated where the image is least informative, at a small fraction of the compute. We read this as evidence that the next gains in tennis PES will come from resolution and temporal precision on small, far-court actors, and from making a single model as good as the ensemble. We also suggest that future comparisons on this benchmark report paired intervals on shared frames. We will share our prediction files and scripts on request to make that possible.

{\small
\bibliographystyle{abbrvnat}
\bibliography{refs}
}

\appendix
\onecolumn
\section{Compute accounting}
\label{sec:compute}

\begin{table}[h]
\centering\small
\caption{\textbf{Inference compute per video frame}, in multiply-accumulates (MACs). Ours are measured with \texttt{thop} on the full model, including temporal mixing and BiGRU, at $224{\times}398$. Baselines are taken from Table 1 of the AdaSpot paper, which reports per 100-frame clip at $224{\times}224$. We confirmed this unit by measuring our 800MF at the same setting: 86.9\,G, against their 84.9--86.3\,G for models of the same size. Values marked $\sim$ are scaled to the $224{\times}398$ inputs of the authors' code by input area. The AdaSpot paper gives two values for AdaSpot-b: 56.78\,G in its Table~1 and 36.78\,G in its Table~6. We use the larger one, which understates our compute disadvantage; the smaller one gives 0.74\,G per video frame and makes our ensemble about $38\times$ more expensive.}
\label{tab:compute}
\begin{tabular}{lcccc}
\toprule
System & Per forward pass & Passes per frame & Total & Source \\
\midrule
Ours, single 800MF, stride 25 & 1.56\,G & 4 & 6.2\,G & measured \\
Ours, single 400MF, stride 25 & 0.77\,G & 4 & 3.1\,G & measured \\
Ours, 5 models, stride 25 (reported) & 7.00\,G & 4 & \textbf{28.0\,G} & measured \\
Ours, 5 models, stride 50 & 7.00\,G & 2 & 14.0\,G & measured \\
AdaSpot-b (half overlap) & 0.57\,G & 2 & 1.1\,G & paper \\
T-DEED-L (3/4 overlap + flip) & $\sim$1.5\,G & 8 & $\sim$12\,G & scaled \\
T-DEED-S (3/4 overlap + flip) & $\sim$0.39\,G & 8 & $\sim$3\,G & scaled \\
E2E-Spot 200MF (half overlap) & $\sim$0.41\,G & 2 & $\sim$0.8\,G & scaled \\
\bottomrule
\end{tabular}
\end{table}

\section{Hard-NMS secondary comparison}
\begin{table}[h]
\centering\small
\caption{\textbf{Both sides with hard NMS} ($w{=}1$, the rule of the original E2E-Spot paper). Ensemble $-$ baseline, 95\% / 98.33\% intervals. The 1-frame lead over AdaSpot-b is significant only before correction. $^\dagger$Not interpreted (cross-copy alignment).}
\begin{tabular}{lcccc}
\toprule
Baseline & @0 & @1 & @2 & @4 \\
\midrule
AdaSpot-b & \negv{$-$2.42} \ci{-3.32}{-1.44} & +0.27 \ci{-0.01}{+0.55} & \pos{+0.21} \ci{+0.05}{+0.39} & \pos{+0.18} \ci{+0.04}{+0.33} \\
T-DEED-L & +4.43$^\dagger$ & \pos{+1.34} \ci{+1.03}{+1.66} & \pos{+0.72} \ci{+0.55}{+0.92} & \pos{+0.44} \ci{+0.30}{+0.61} \\
T-DEED-S & +7.57$^\dagger$ & \pos{+2.40} \ci{+2.04}{+2.77} & \pos{+1.05} \ci{+0.84}{+1.27} & \pos{+0.60} \ci{+0.44}{+0.77} \\
E2E-Spot & +4.91$^\dagger$ & \pos{+1.95} \ci{+1.61}{+2.28} & \pos{+0.69} \ci{+0.51}{+0.86} & \pos{+0.40} \ci{+0.26}{+0.55} \\
\bottomrule
\end{tabular}
\end{table}

\section{Reproducibility}
Baselines were run from \texttt{arturxe2/T-DEED} at commit \texttt{d953b4d} (checkpoints \texttt{Tennis\_big}, SHA-256 prefix \texttt{ad5cd815}, and \texttt{Tennis\_small}, \texttt{685b87c6}) and \texttt{arturxe2/AdaSpot} at commit \texttt{6a46bbc} (checkpoint \texttt{Tennis\_big-1}, \texttt{8fc9958a}). E2E-Spot used the official release. Bootstrap: clip unit, $B{=}10{,}000$, seed 20261203. The prediction files of all systems, the scoring and bootstrap code, the per-video alignment offsets and the timestamped registration log are available from the authors on request.

\end{document}